\documentclass[letterpaper]{article}
\usepackage{aaai2027}

\usepackage[hyphens]{url}
\usepackage{graphicx}
\usepackage{natbib}
\usepackage{caption}
\usepackage{amsmath}
\usepackage{algorithm}
\usepackage{algorithmic}
\usepackage{multirow}
\usepackage[table]{xcolor}
\usepackage{makecell}

\usepackage{newfloat}
\usepackage{listings}
\usepackage{amsfonts}
\DeclareCaptionStyle{ruled}{labelfont=normalfont,labelsep=colon,strut=off}
\floatstyle{ruled}
\newfloat{listing}{tb}{lst}{}
\floatname{listing}{Listing}

\usepackage{booktabs}
\definecolor{mygrey}{gray}{0.9}

\title{QADA: Quality-Aware Data Augmentation for Verilog Code Generation}

\author{
    Kexin Chen\textsuperscript{\rm 1},
    Yi Liu\textsuperscript{\rm 2},
    Dongsheng Zuo\textsuperscript{\rm 2},
    Xuhang Wang\textsuperscript{\rm 3},
    Qiang Xu\textsuperscript{\rm 2},
    Gang Chen\textsuperscript{\rm 1}\corresponding
}
\affiliations{
    \textsuperscript{\rm 1}Nanjing University of Aeronautics and Astronautics, Nanjing, China\\
    \textsuperscript{\rm 2}The Chinese University of Hong Kong, Hong Kong SAR, China\\
    \textsuperscript{\rm 3}Shanghai Jiao Tong University, Shanghai, China\\
    \{chenkexin0430, gangchensh\}@nuaa.edu.cn\\
    \{yliu22, dszuo, qxu\}@cse.cuhk.edu.hk\\
    wangxuhang@sjtu.edu.cn
}

\newcommand{\origin}{\textsc{Origin}}
\newcommand{\qadau}{\textsc{QADA-Unfiltered}}
\newcommand{\qadaa}{\textsc{QADA-Augmented}}
\newcommand{\adp}{\operatorname{ADP}}

\begin{document}

\maketitle

\begin{abstract}
Large language models have shown promising capabilities in Verilog
code generation, but their performance remains limited by training-data
quality. Functionally equivalent RTL implementations are not equally
valuable as training examples: different RTL structures can produce
substantially different hardware after synthesis. Existing Verilog
corpora and augmentation methods largely overlook this distinction,
focusing on functional correctness and corpus scale without considering
implementation quality. We present \textbf{QADA}, a quality-aware data
augmentation framework that uses post-synthesis quality as an explicit
signal for RTL training-data construction. QADA generates structurally
diverse implementations through rule-guided e-graph rewriting, validates
them against their original designs, and retains variants with favorable
synthesis outcomes. On RTLLM v2.0, QADA improves Functional Pass@10
from 25.93\% with the size-matched duplication control to 42.26\%,
surpassing the strongest prior-work-inspired augmentation baseline at
35.50\%. On the six jointly synthesis-evaluable tasks, the QADA-trained
model produces the most valid candidates on every task and achieves the
lowest average ADP on five of them. These results show that synthesis
feedback provides a useful data-construction signal beyond functional
correctness and corpus scale alone.
\end{abstract}

\begin{links}
    \link{Code and supplementary material}{https://github.com/KexinChen0430/QADA}
\end{links}

\section{Introduction}

Large language models (LLMs) have recently shown promising capabilities in automatic register-transfer level (RTL) generation, enabling synthesizable hardware descriptions to be produced from natural-language specifications~\cite{thakur2024verigen,liu2024rtlcoder,zhao2025codev,liu2025deeprtl}. Benchmarks such as VerilogEval~\cite{liu2023verilogeval} and RTLLM~\cite{lu2024rtllm} have accelerated this research direction by providing standardized evaluations of syntactic validity and functional correctness. Nevertheless, reliable RTL generation remains challenging: even advanced models frequently produce Verilog that fails to compile or does not satisfy the intended functionality. While prior studies have primarily improved model architectures, prompting strategies, and inference procedures, a complementary question has received less attention: \emph{what kind of RTL implementations should a model learn from?}

Multiple RTL implementations can realize the same functionality yet produce substantially different hardware after logic synthesis because of differences in logic structure, operator selection, and expression formulation. Some implementations result in smaller area or shorter critical paths, whereas others yield inferior quality of results (QoR). Existing RTL corpora, however, rarely associate the same functional specification with multiple verified implementations or filter these implementations according to their post-synthesis quality. Consequently, RTL generation models receive limited supervision about which functionally correct implementation patterns are more likely to lead to efficient synthesized hardware. Increasing the exposure of models to such patterns may therefore improve both generation correctness and downstream implementation quality. A natural approach is to augment existing corpora with alternative implementations of the same functionality. Simply adding RTL designs, however, does not provide aligned supervision between a functional intent and its alternative implementations. LLM-based rewriting offers greater flexibility, but it explores an open program space and does not inherently preserve hardware semantics. Small modifications to expression widths, signedness, truncation behavior, reset logic, or sequential assignments may change circuit functionality. Although incorrect variants can be removed through additional verification, a high rejection rate reduces the reliability and efficiency of LLM-based data augmentation. E-graph rewriting provides a more structured alternative. Rather than generating code freely, an e-graph expands a constrained expression space by repeatedly applying validated equivalence rules. Existing e-graph-based RTL techniques, however, have primarily focused on optimizing individual circuits~\cite{coward2022automatic,coward2023automating,coward2024constraint,wanna2023multiplier}. They commonly extract one or a small number of implementations according to predefined cost models, leaving the diversity represented in the e-graph largely unexploited for training-data construction. Moreover, static cost estimates may not accurately predict post-synthesis QoR, which also depends on technology mapping, synthesis optimizations, and timing constraints.

In this work, we revisit e-graph-based RTL rewriting from a data-centric perspective and present \textbf{QADA}, a quality-aware data augmentation framework for Verilog code generation. QADA uses validated rewrite rules to explore structurally diverse RTL candidates within a constrained equivalence space and applies Yosys-based equivalence checking as an independent validation step to remove candidates affected by Verilog-specific semantic edge cases. Each verified candidate is then evaluated through logic synthesis, and variants with improved post-synthesis area-delay product (ADP) are retained. In this way, QADA constructs a corpus containing multiple verified implementations of the same functionality while biasing the training distribution toward RTL structures with favorable synthesis outcomes. We evaluate QADA by fine-tuning Meta-Llama-3-8B-Instruct on different RTL training corpora under matched experimental settings. On RTLLM v2.0~\cite{lu2024rtllm}, the QADA-augmented corpus improves syntax and functional Pass@k over the original corpus and size-matched augmentation baselines, including LLM-generated variants, additional open-source RTL, and unfiltered e-graph variants. Post-synthesis evaluation further shows favorable implementation-quality results for functionally correct RTL generated by the QADA-trained model. These results indicate that reliable structural augmentation and synthesis-guided sample selection provide complementary benefits for constructing RTL generation datasets. Our main contributions are as follows:
\begin{itemize}
\item We formulate RTL data augmentation as a quality-aware data construction problem in which alternative implementations are evaluated not only for functional equivalence but also for their post-synthesis implementation quality.
\item We propose QADA, which combines rule-guided e-graph exploration, equivalence checking, and synthesis-guided quality selection to construct a structurally diverse and synthesis-aware RTL training corpus.
\item We evaluate QADA on RTLLM v2.0 and show that it improves syntax and functional generation performance over the original corpus and multiple size-matched augmentation baselines, while also yielding favorable post-synthesis QoR for generated RTL.
\end{itemize}

\section{Background}

\subsection{Verilog Code Generation and Data Augmentation}

Prior work has improved RTL generation through domain adaptation, instruction tuning, and data construction. RTLCoder ~\cite{liu2024rtlcoder} constructs instruction--RTL pairs for supervised fine-tuning, while VerilogEval ~\cite{liu2023verilogeval} and CodeV~\cite{zhao2025codev} derive natural-language supervision from existing RTL through functional description and multilevel summarization. DeepRTL~\cite{liu2025deeprtl} studies instruction construction at repository scale, and datasets such as DeepCircuitX ~\cite{li2025deepcircuitx} and OpenRTLSet ~\cite{wang2025openrtlset} increase the coverage of available RTL. These approaches improve corpus scale, diversity, or instruction quality, but generally retain one RTL target per functionality and do not distinguish equivalent implementations by post-synthesis quality. RTLRewriter~\cite{yao2024rtlrewriter} and SymRTLO~\cite{wang2026symrtlo} instead modify existing RTL using LLM-guided transformations, synthesis feedback, symbolic reasoning, or AST
templates. Although flexible, open-ended generation may change bit-width, signedness, or sequential semantics and therefore requires independent validation. Moreover, these methods primarily refine individual designs rather than construct size-matched training corpora. E-graph-based RTL methods provide a structured alternative by exploring equivalent expressions through rewrite rules. Existing techniques, including the work of Coward et al.~\cite{coward2022automatic,coward2023automating,coward2024constraint}, OptiMult~\cite{wanna2023multiplier}, and ROVER~\cite{coward2024rover}, leverage e-graph-based optimization for datapath and arithmetic structures. These methods typically extract one or a small number of optimized implementations according to predefined cost objectives, leaving many equivalent implementations unexplored for training-data construction.

\subsection{Equivalence-Preserving RTL Rewriting}

Equivalence-preserving rewriting provides an effective mechanism for exploring structurally different implementations of the same functionality. An e-graph is a data structure originally developed to compactly represent equivalence relations among expressions~\cite{nelson1980fast}. Through equality saturation~\cite{willsey2021egg,tate2009equality,joshi2002denali}, rewrite rules repeatedly add alternative expressions without removing existing representations. An e-graph consists of equivalence classes (e-classes) and expression nodes (e-nodes). Each e-node represents an operation over child e-classes, while each e-class groups expressions that are equivalent under the applied rewrite rules and their associated preconditions. By retaining all derived representations, equality saturation explores different rewrite sequences without requiring a manually specified rule order.

\begin{figure}[!t]
\centering
\includegraphics[width=1\linewidth]{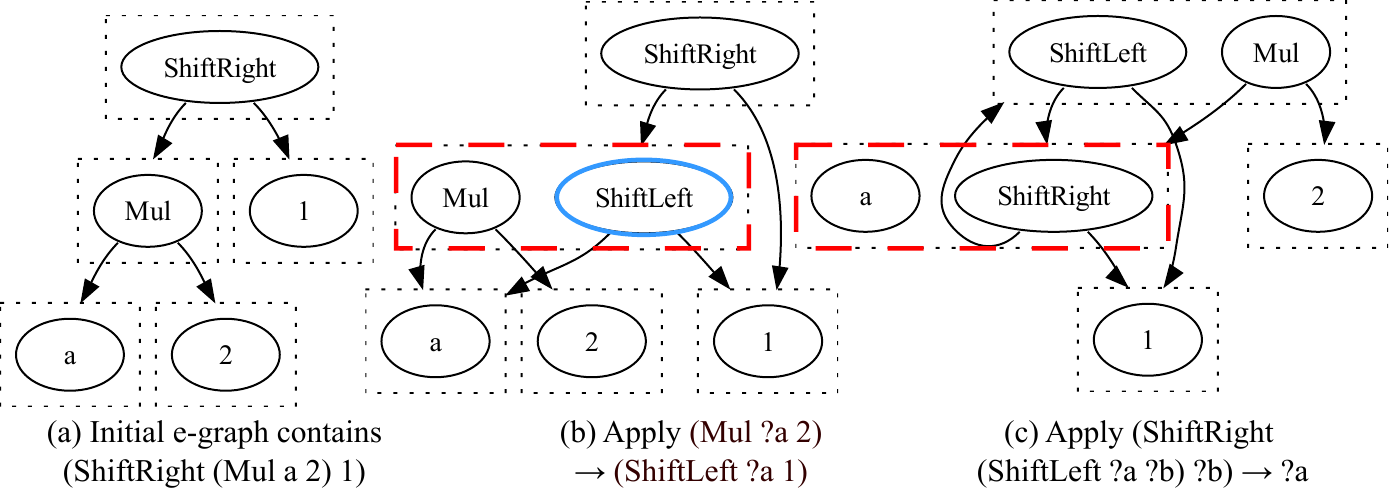}
\caption{E-graph rewriting until equality saturation. Dashed boxes indicate equivalence classes. Blue nodes are newly added terms, red dashed boxes denote modified e-classes.}
\label{fig_egg}
\end{figure}

Figure~\ref{fig_egg} illustrates this process under explicit width and signedness conditions. Let $a$ be an unsigned $w$-bit value, and assume that the intermediate multiplication and shift expressions use at least $w+1$ bits so that the left shift does not discard any significant bit. Figure~\ref{fig_egg}a shows the initial expression $(a\times2)\gg1$. In Fig.~\ref{fig_egg}b, the width-preserving strength-reduction rule $a\times2 \rightarrow a\ll1$ introduces an alternative representation into the same e-class. In Fig.~\ref{fig_egg}c, the rule $(a\ll1)\gg1\rightarrow a$ merges the corresponding e-classes because the widened intermediate representation prevents information loss. The expression $a$ is consequently represented in the same e-class as the original expression and can be selected during extraction. Compared with open-ended code generation, e-graph rewriting explores a constrained expression space through predefined rewrite rules. Width or sign-sensitive rules are enabled only when their preconditions are satisfied, providing a more reliable mechanism for preserving RTL functionality.

\begin{table}[t]
\centering
\setlength{\tabcolsep}{2.4pt}
\begin{tabular}{lcc}
\toprule
Design & ADP ($\mu m^2 \cdot \mathrm{ns}$) & Status \\
\midrule
Original: $(A \ll B) \ll C$
& 844.95 & Baseline \\

Variant A: $A \ll (B+C)$
& \textbf{479.26} & Retained \\

Variant B: $A*(1 \ll (B+C))$
& \textbf{528.26} & Retained \\

\bottomrule
\end{tabular}
\caption{Post-synthesis ADP of equivalent RTL implementations under identical synthesis settings. ADP is the product of combinational cell area and critical-path delay; variants with lower ADP than the original are retained.}
\label{tab_adp_compare}
\end{table}

\begin{figure*}[!t]
  \centering
  \includegraphics[width=1\linewidth]{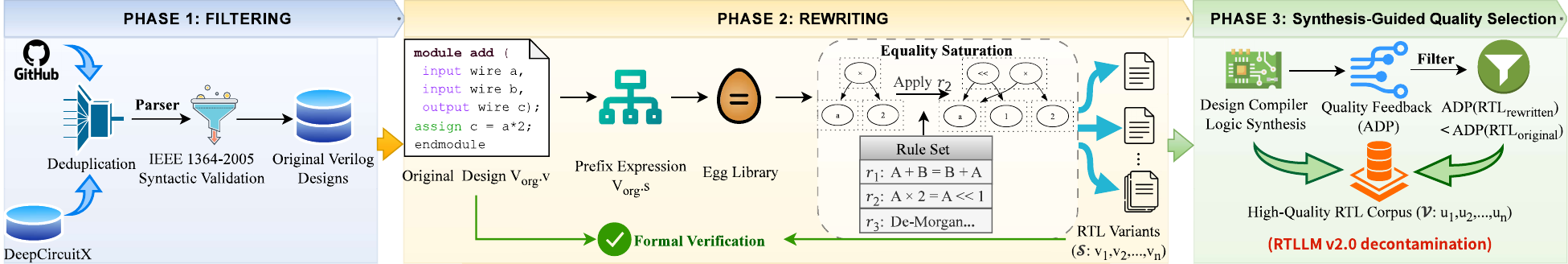}
  \caption{Overview of QADA, a quality-aware data augmentation framework for Verilog code generation. RTL designs are filtered, rewritten through equivalence-preserving e-graph transformations, verified for functional equivalence, and evaluated using synthesis-guided ADP to construct a structurally diverse training corpus with improved synthesis performance.}
  \label{flow}
\end{figure*}

\section{Methodology}

\subsection{Overview of QADA}
QADA constructs a quality-aware pipeline for augmenting RTL training corpora, as illustrated in Fig.~\ref{flow}. We first collect RTL designs from selected open-source GitHub repositories
and DeepCircuitX~\cite{li2025deepcircuitx}. Exact and near-duplicate designs are removed using normalized RTL tokens, MinHash-based candidate detection, and Jaccard similarity~\cite{broder1997resemblance}. The remaining designs are processed using the Verilog parser~\cite{chen2023incremental}, and designs that cannot be parsed within the supported IEEE 1364-2005 Verilog subset are discarded~\cite{ieee1364_2005}. Each retained design is converted from its abstract syntax tree into a prefix expression suitable for e-graph rewriting. QADA then applies 76 arithmetic, logical, bitwise, and shift rewrite rules, subject to applicable width and signedness conditions, to explore structurally different representations of the original computation. Unlike conventional e-graph optimization, which typically extracts a single expression according to a predefined cost function, QADA samples a bounded set of alternative expressions from the e-graph. Each extracted S-expression is translated back into a complete Verilog design, yielding $\mathcal{S}=\{v_1,v_2,\ldots,v_n\}$ for an original design $V_{\mathrm{org}}$. The extracted candidates preserve equivalence under the applied rewrite rules. Nevertheless, the semantics of the materialized Verilog design may depend on context-determined expression widths, signedness propagation, and truncation. We therefore apply Yosys-based equivalence checking to every candidate as an independent end-to-end validation step. Candidates that fail parsing, elaboration, or equivalence checking are discarded. Finally, each verified candidate is synthesized under the same settings as its corresponding original design, and ADP is used as the implementation-quality metric. QADA retains only candidates whose ADP is lower than that of the original design. The retained variants ${\mathcal{V}=\{u_1,u_2,\dots,u_n\}}$ are added to the original corpus to form the QADA-augmented training dataset.

\subsection{Rewrite}

QADA performs rule-guided rewriting over eligible expression subtrees while preserving the surrounding RTL structure. We parse each design using the Verilog parser~\cite{chen2023incremental} and discard designs outside its supported Verilog subset~\cite{ieee1364_2005}. Eligible arithmetic, logical, bitwise, and shift expressions are translated from the AST into prefix-form S-expressions, while module interfaces, declarations, procedural controls, and sequential boundaries remain unchanged. After rewriting, each extracted expression is substituted back into its original AST location to produce complete Verilog RTL. QADA uses 76 rules derived from algebraic identities, compiler optimizations, and hardware-oriented transformations, covering constant folding, strength reduction, Boolean identities, and bit-level optimization. Width- and signedness-sensitive rules are applied only when their applicability conditions hold; the complete rule set and conditions are provided in the supplementary material. During equality saturation, applicable rules add equivalent expressions to existing e-classes without requiring a predefined application order. Since the represented equivalence space can grow rapidly, QADA uses bounded randomized extraction rather than exhaustive enumeration. For each original design, we extract up to 20 candidate implementations and retain only unique expression-level S-expressions, removing duplicate structures and formatting-only differences. Before ADP filtering, each design yields 6.29 distinct variants on average. At the 20-candidate extraction limit, an average of 11.67\% of verified-and-synthesized candidates improve parent ADP. If none improves, the original RTL is retained. Randomized extraction only determines which candidates are sampled from the equivalence space; all extracted variants are subsequently validated through equivalence checking and logic synthesis.

\subsubsection{Rewrite Scope and Validation} QADA rewrites only eligible expression subtrees and does not modify module interfaces, event controls, state elements, reset structure, memory organization, or pipeline boundaries. Rewritable expressions may occur in continuous assignments and in the combinational expressions of procedural assignments, conditional statements, and next-state or output logic. For sequential designs, QADA therefore changes only the combinational computation between state elements while preserving the original register and control boundaries. It does not perform retiming, FSM re-encoding, memory restructuring, or pipeline modification. Although the rewrite rules are designed to preserve equivalence under their applicability conditions, the semantics of a materialized Verilog expression may additionally depend on context-determined widths, signedness propagation, truncation, and constant sizing. QADA therefore checks every generated candidate against its original design using Yosys-based equivalence checking. Because state elements and sequential boundaries are preserved, the original and rewritten designs retain a direct correspondence between registers, allowing the associated combinational next-state and output logic to be compared. Candidates that fail parsing, elaboration, or equivalence checking are discarded before synthesis. Candidates that subsequently fail logic synthesis are excluded from the post-synthesis quality evaluation.

\begin{table*}[!t]
\centering
\setlength{\tabcolsep}{5pt}
\begin{tabular}{llcccccccc}
\toprule
\multirow{2}{*}{Source} & \multirow[c]{2}{*}{\makecell{Benchmark\\Category}}
& \multicolumn{4}{c}{Origin}
& \multicolumn{4}{c}{QADA-Augmented} \\
\cmidrule(lr){3-6} \cmidrule(lr){7-10}
 & &  \#Cells & Area & Delay & ADP  & \#Cells & Area & Delay & ADP\\
\midrule

\multirow{6}{*}{\makecell{Deep-\\CircuitX\\}} & ALU        & 1506  & 1267.31 & 2.23 & 2826.10 & 1518  & 1185.03 & 2.08  & 2464.86(\textbf{-12.78\%}) \\
 & FMA        & 4820  & 4282.61 & 4.28 & 18329.59 & 4908 & 4346.37 & 4.08  & 17733.19(\textbf{-3.25\%}) \\
 & Shifter    & 640   & 429.79  & 0.34 & 146.13 & 640 & 429.54 & 0.29  & 124.56(\textbf{-14.76\%}) \\
 & MUX        & 4245  & 3225.73 & 1.58  & 5096.65 & 3972 & 3130.22 & 1.54  & 4820.54(\textbf{-5.42\%}) \\
 &  MCM        & 7255  & 5005.85 & 2.72 & 13615.92 & 5589 & 4160.14 & 2.68  & 11149.18(\textbf{-18.12\%}) \\
 &  FIR Filter & 30836 & 28008.16 & 0.29 & 8122.37 & 30741 & 26876.03 & 0.29   & 7794.23(\textbf{-4.04\%})\\

\multirow{2}{*}{\makecell{Large\\ Designs}} & \textbf{MIPS CPU} & 51126 & 32027.94 & 6.47  & 207220.77 & 45922 & 28167.68 & 6.43  & 181118.17(\textbf{-12.59\%})\\

 & \textbf{VexRiscv} & 141961 & 97788.59 & 2.58 & 252294.58 & 141921 & 97738.07 & 2.49  & 243367.80(\textbf{-3.54\%})\\

\midrule
\multicolumn{2}{c}{\textbf{Average Decrease}} & - & - & - & - & \textbf{-4.66\%} & \textbf{-5.13\%} & \textbf{-4.28\%} & \textbf{-9.31\%} \\

\bottomrule
\end{tabular}
\caption{Post-synthesis implementation quality comparison between the original RTL design corpus (\textit{Origin}) and the QADA-augmented corpus constructed based on \textit{Origin} (\textit{QADA-Augmented}) across representative RTL benchmark categories. Each row reports the average synthesis results over all RTL designs in the corresponding benchmark category. All designs are synthesized under identical constraints using the TSMC 28nm standard-cell library. Cell count, area, delay, and ADP are reported, with ADP serving as the primary quality metric. The ADP improvement achieved by QADA for each benchmark category is highlighted in bold. Area is reported in $\mu m^2$, delay in $ns$, and ADP in $\mu m^2 \cdot ns$.}
\label{tab:benchmark_results}
\end{table*}

\subsection{Synthesis-Guided Quality Selection}

Each generated candidate is translated back into complete Verilog RTL and independently checked against its original design using Yosys~\cite{wolf2013yosys}. We construct a miter circuit~ \cite{brand1993verification} and apply SAT-based equivalence checking~\cite{gupta2006sat} to detect bit-accurate behavioral differences between the original and rewritten implementations. For sequential designs, QADA preserves state elements and sequential boundaries, allowing the corresponding combinational next-state and output logic to be compared under shared inputs and state variables. Candidates that fail parsing, elaboration, or equivalence checking are discarded before synthesis. Candidates that pass equivalence checking are synthesized using Synopsys Design Compiler (DC). Each candidate and its corresponding original design are evaluated using the same technology library, timing constraints, synthesis script, and optimization settings. We evaluate post-synthesis implementation quality using the ADP:

\begin{equation}
\operatorname{ADP}(V)
=
A_{\mathrm{comb}}(V)
\times
D_{\mathrm{crit}}(V),
\label{eq:adp}
\end{equation}

where $A_{\mathrm{comb}}(V)$ denotes the post-synthesis combinational cell area and $D_{\mathrm{crit}}(V)$ denotes the critical-path delay reported by DC. Because QADA preserves registers, memories, and other state elements, combinational area isolates the implementation changes introduced by expression rewriting. Candidates that fail synthesis or do not produce valid area and delay reports are excluded from quality evaluation. Post-synthesis evaluation captures implementation effects that may not be reflected by static expression-level cost models, including technology mapping, logic optimization, and timing-driven restructuring. Functionally equivalent RTL expressions may therefore produce different mapped netlists and ADP values. For example, Table~\ref{tab_adp_compare} compares three equivalent RTL implementations that are equivalent under the applicable width conditions. Under our synthesis setup, $(A\ll B)\ll C$ and $A\ll(B+C)$ produce different ADP values, with the latter yielding a lower-ADP implementation. For each original design $V_{\mathrm{org}}$, QADA retains candidates whose ADP is lower than that of the original design. This synthesis-guided selection biases the augmented corpus toward verified RTL implementations with favorable post-synthesis ADP.

\begin{table*}[t]
\centering
\setlength{\tabcolsep}{2.3pt}
\begin{tabular}{lcccccccc}
\toprule
\multirow{2}{*}{Training Dataset}
& \multirow{2}{*}{Data Construction}
& \multirow{2}{*}{\makecell{\# Train\\ Designs}}
& \multicolumn{3}{c}{Syntax}
& \multicolumn{3}{c}{Function} \\
\cmidrule(lr){4-6} \cmidrule(lr){7-9}
& & & Pass@1 & Pass@5 & Pass@10 & Pass@1 & Pass@5 & Pass@10 \\
\midrule

Base Model
& --
& --
& 22.40\% & 45.29\% & 52.40\%
& 8.30\% & 16.89\% & 20.28\% \\

Origin
& Original corpus
& 20428
& 29.10\% & 58.47\% & 67.86\%
& 8.70\% & 19.08\% & 22.77\% \\

Origin-Duplicated
& Resampled original corpus
& 78530
& 31.80\% & 61.34\% & 72.54\%
& 9.60\% & 23.44\% & 25.93\% \\
\midrule

Origin-LLMRewrite
& LLM-based RTL rewriting
& 78530
& 32.80\% & 64.70\% & 73.05\%
& 9.00\% & 22.41\% & 28.14\% \\

Origin-OpenRTLSet
& Additional open-source RTL
& 78530
& 33.60\% & 63.64\% & 71.46\%
& 8.80\% & 21.33\% & 27.39\% \\

Origin-VerilogEval
& Description synthesis
& 78530
& 36.30\% & 68.02\% & 76.05\%
& 10.50\% & 26.02\% & 30.03\% \\

Origin-CodeV
& Multilevel summaries
& 78530
& 39.20\% & 71.56\% & 80.16\%
& 13.00\% & 29.24\% & 35.50\% \\
\midrule

QADA-Unfiltered
& Rewriting without quality awareness
& 78530
& 40.30\% & 69.21\% & 81.45\%
& 17.90\% & 32.34\% & 36.07\% \\

\textbf{QADA-Augmented}
& \textbf{Quality-aware augmentation}
& \textbf{78530}
& \textbf{46.50\%} & \textbf{81.92\%} & \textbf{84.70\%}
& \textbf{21.90\%} & \textbf{37.53\%} & \textbf{42.26\%} \\

\bottomrule
\end{tabular}
\caption{RTL generation performance under different training-corpus
construction strategies. \textit{Origin} contains 20,428 designs; all
augmentation corpora are size-matched at 78,530 designs.
\textit{Origin-Duplicated} controls for additional training exposure,
while \textit{Origin-VerilogEval} and \textit{Origin-CodeV} implement
prior code-to-description augmentation strategies. QADA variants use
verified e-graph rewriting, with synthesis-guided selection applied
only to \textit{QADA-Augmented}. Higher Pass@$k$ is better.}
\label{tab:passk_comparison}
\end{table*}

\section{Experiments}

\subsection{Experimental Settings}

\textbf{Training Corpora.} The decontaminated \textsc{Origin} corpus contains 20,428 RTL designs. We construct seven comparison corpora of 78,530 examples: \textsc{Origin-Duplicated}, obtained by resampling \textsc{Origin}; \textsc{Origin-LLMRewrite}, augmented with LLM-rewritten variants; \textsc{Origin-OpenRTLSet}, augmented with open-source RTL~\cite{wang2025openrtlset}; \textsc{Origin-VerilogEval} and \textsc{Origin-CodeV}, implementing prior code-to-description strategies; and the two QADA variants. For the code-to-description baselines, Meta-Llama-3-8B-Instruct generates one annotation per Origin design at temperature 0.4. \textsc{Origin-VerilogEval} uses a concise functional specification~\cite{liu2023verilogeval}, whereas \textsc{Origin-CodeV} combines module-, block-, and implementation-level summaries~\cite{zhao2025codev}. Both retain the original RTL as the target, and the resulting pairs are resampled to 78,530 examples with seed 42. To isolate synthesis-guided selection, \textsc{QADA-Unfiltered} and \textsc{QADA-Augmented} use the same parents, per-parent augmentation budget, original-to-augmented ratio, and sampling seed. The former randomly samples verified e-graph variants, whereas the latter selects only variants with lower ADP than their parent designs. Annotation prompts and sampling details are provided in the supplementary material. \textbf{RTL Synthesis.} We synthesize all original, rewritten, and model-generated RTL using Synopsys Design Compiler and a TSMC 28-nm standard-cell library. Paired designs use identical libraries, scripts, operating conditions, constraints, and optimization settings. The primary clock period is 20\,ns, and ADP is computed from combinational cell area and critical-path delay. Candidates that fail elaboration or synthesis, or yield invalid reports, are excluded. Clock-period sweeps over 10, 20, 30, 50, 80, and 100\,ns with explicit slack checks preserve QADA's relative advantage. \textbf{Dataset Decontamination.} All corpora are decontaminated against RTLLM v2.0~\cite{lu2024rtllm}. Exact duplicates are detected using hashes of normalized Verilog. Near duplicates are retrieved using MinHash over token 5-grams and compared using exact Jaccard similarity~\cite{broder1997resemblance}. Samples with similarity at least 0.8 are removed, and those above 0.6 are manually inspected for shared functionality, structure, interfaces, and provenance. Removing a parent also removes all derived variants. This process eliminates over 3,000 original designs and nearly 10,000 variants. No exact evaluation match remains, and the maximum retained Jaccard similarity is 0.093. \textbf{Fine-Tuning and Decoding.} We fine-tune Meta-Llama-3-8B-Instruct~\cite{grattafiori2024llama} using LoRA~\cite{hu2022lora} with LLaMA-Factory~\cite{zheng2024llamafactory}. Each target is a complete Verilog implementation; instructions are module declarations for RTL-target corpora and generated descriptions for the VerilogEval- and CodeV-style baselines. We use LoRA rank 8, batch size 4, eight gradient-accumulation steps, learning rate $1\times10^{-4}$ with cosine decay and 10\% warmup, maximum sequence length 2048, and bf16 precision. The main results use one training epoch on an NVIDIA L40 GPU with seed 42. The size-matched corpora receive the same number of optimizer updates, while \textsc{Origin} serves as the smaller unaugmented reference. For each RTLLM v2.0 task, we generate 20 candidates with temperature 0.5, top-$p$ 1.0, and seed 42. Across size-matched experiments, only the training corpus changes; all training, decoding, prompting, processing, and evaluation settings are fixed. No iterative repair is used. We report Syntax and Functional Pass@$k$ following RTLLM v2.0~\cite{lu2024rtllm}. \textbf{Post-Synthesis QoR Evaluation.} A generated candidate is valid if it passes the functional testbench, synthesizes successfully, and yields non-zero area and delay. We report the valid-candidate count and average ADP. Cross-method comparisons use the six RTLLM v2.0 tasks for which every corpus produces at least one valid candidate. This common-support criterion is independent of the observed ADP values.

\subsection{RTL Augmentation Results}

We first examine whether QADA can identify functionally equivalent RTL variants with improved post-synthesis quality. Table~\ref{tab:benchmark_results} reports the results for representative design categories, together with two larger processor designs evaluated separately. For each category, the original designs and their QADA variants are synthesized under identical settings, and ADP is computed from combinational cell area and critical-path delay. QADA identifies lower-ADP variants in every evaluated category. The reported results correspond to a macro-average ADP reduction of 9.31\% across the benchmark categories and processor designs. The largest reductions are observed for MCM (18.12\%), Shifter (14.76\%), and ALU (12.78\%). These designs contain frequent arithmetic, shift, and bit-level expressions to which multiple rewrite rules can apply. Their results suggest that interactions among strength reduction, algebraic simplification, constant folding, and shift normalization expose RTL structures that are mapped more favorably by the synthesis tool. Improvements are also observed for FMA, MUX, and FIR designs, although their magnitudes vary with the available rewriting opportunities and the behavior of technology mapping.

We further evaluate QADA on a MIPS CPU and VexRiscv, an open-source five-stage pipelined RISC-V processor. QADA reduces their ADP by 12.59\% and 3.54\%, respectively; the synthesized VexRiscv design contains approximately 140K cells. These results show that the rewriting and validation pipeline can be applied beyond small arithmetic kernels. In processor-scale RTL, eligible rewrites are distributed across control expressions, datapath selection, and arithmetic logic, so the observed QoR change reflects their cumulative effect rather than a single dominant transformation. The consistent improvements on these larger designs indicate that QADA can discover useful optimization opportunities even when rewrite effects are distributed across diverse RTL structures. Because QADA explicitly retains variants with lower ADP than their corresponding original designs, Table~\ref{tab:benchmark_results} primarily characterizes the coverage and magnitude of the improvements found by the augmentation pipeline. The downstream experiments in the following sections evaluate whether training on these selected variants improves RTL generation performance and the quality of model-generated hardware.

\begin{table*}[!t]
\centering

\setlength{\tabcolsep}{3pt}
\begin{tabular}{lcccccc}
\toprule
\multicolumn{7}{c}{\textbf{(a) Original and prior augmentation baselines}} \\
\midrule
\multirow{2}{*}{RTLLM v2.0 Benchmark}
& \multicolumn{6}{c}{
Average ADP ($\mu\mathrm{m}^{2}\!\cdot\!\mathrm{ns}$)
(\#Valid designs / 20)} \\
\cmidrule(lr){2-7}
& Origin
& \makecell{Origin-\\Duplicated}
& \makecell{Origin-\\LLMRewrite}
& \makecell{Origin-\\OpenRTLSet}
& \makecell{Origin-\\VerilogEval}
& \makecell{Origin-\\CodeV} \\
\midrule

alu
& 1896.33 (3/20)
& 1763.24 (6/20)
& 1547.17 (5/20)
& 1833.38 (7/20)
& 1643.20 (8/20)
& 1826.41 (4/20) \\

adder\_64bit
& 2186.39 (6/20)
& 2818.87 (6/20)
& 2037.92 (3/20)
& 2031.82 (4/20)
& 2289.30 (6/20)
& 2236.92 (8/20) \\

sub\_64bit
& 1503.97 (7/20)
& 1427.26 (9/20)
& 1489.55 (6/20)
& 828.39 (12/20)
& 1135.10 (8/20)
& 1476.55 (11/20) \\

multi\_16bit
& 808.20 (5/20)
& 724.45 (7/20)
& 642.23 (6/20)
& 618.22 (6/20)
& 773.32 (8/20)
& \textbf{606.74 (3/20)} \\

radix2\_div
& 123.63 (4/20)
& 114.78 (8/20)
& 139.14 (6/20)
& 100.15 (4/20)
& 99.36 (3/20)
& 116.50 (9/20) \\

RAM
& 287.69 (3/20)
& 259.83 (7/20)
& 189.89 (8/20)
& 191.53 (6/20)
& 223.77 (9/20)
& 209.20 (5/20) \\

\bottomrule
\end{tabular}

\medskip

\begin{tabular}{lcccc}
\toprule
\multicolumn{5}{c}{\textbf{(b) Controlled comparison of QADA variants}} \\
\midrule
\multirow{2}{*}{RTLLM v2.0 Benchmark}
& \multicolumn{3}{c}{
Average ADP ($\mu\mathrm{m}^{2}\!\cdot\!\mathrm{ns}$)
(\#Valid designs / 20)}
& \multirow{2}{*}{\makecell{ADP reduction\\vs. Origin-Duplicated}} \\
\cmidrule(lr){2-4}
& Origin-Duplicated
& QADA-Unfiltered
& QADA-Augmented
& \\
\midrule

alu
& 1763.24 (6/20)
& 1754.67 (6/20)
& \textbf{1077.26 (12/20)}
& \textbf{-38.90\%} \\

adder\_64bit
& 2818.87 (6/20)
& 1853.76 (8/20)
& \textbf{1703.28 (9/20)}
& \textbf{-39.58\%} \\

sub\_64bit
& 1427.26 (9/20)
& 847.22 (10/20)
& \textbf{741.62 (18/20)}
& \textbf{-48.04\%} \\

multi\_16bit
& 724.45 (7/20)
& 625.88 (8/20)
& 609.96 (13/20)
& \textbf{-15.80\%} \\

radix2\_div
& 114.78 (8/20)
& 80.51 (7/20)
& \textbf{43.39 (14/20)}
& \textbf{-62.20\%} \\

RAM
& 259.83 (7/20)
& 202.87 (10/20)
& \textbf{176.88 (16/20)}
& \textbf{-31.92\%} \\

\bottomrule
\end{tabular}

\caption{Post-synthesis quality of generated RTL on the six common-support tasks from RTLLM v2.0. A task is included only when every compared training corpus produces at least one functionally correct candidate that synthesizes successfully and yields non-zero ADP; the selection criterion is independent of the observed ADP values. Each model generates 20 candidates per task. Entries report average ADP over valid candidates, followed by the number of valid candidates. Panel (a) compares the original corpus with prior augmentation strategies, while Panel (b) compares the size-matched duplication control with the two QADA variants. ADP is computed as combinational cell area multiplied by critical-path delay under identical TSMC 28-nm synthesis settings. Bold values denote the lowest ADP across all compared methods for each task. Lower ADP is better.}
\label{tab:generated_qor}
\end{table*}

\subsection{Downstream RTL Generation Results}

We evaluate whether QADA improves downstream RTL generation by fine-tuning Meta-Llama-3-8B-Instruct on each training corpus using the configuration described in Experimental Settings. Following DeepRTL~\cite{liu2025deeprtl}, Each example uses an Alpaca-style format, with module declarations as instructions for RTL-target corpora and generated descriptions for the VerilogEval- and CodeV-style baselines. We evaluate all models on the 50 tasks in RTLLM v2.0~\cite{lu2024rtllm}. Syntax Pass@$k$ measures whether a generated candidate compiles successfully, while Functional Pass@$k$ additionally requires it to pass the provided simulation testbench. Pass@$k$ is computed using the standard unbiased estimator~\cite{chen2021evaluating}:

\begin{equation}
\operatorname{Pass@}k
=
\mathbb{E}_{\mathrm{problems}}
\left[
1-
\frac{\binom{n-c}{k}}{\binom{n}{k}}
\right],
\label{pass}
\end{equation}

where $n=20$ is the number of candidates generated per task and $c$ is
the number that satisfies the corresponding syntax or functional
criterion. Table~\ref{tab:passk_comparison} summarizes the results.
Fine-tuning on \textit{Origin} improves all metrics over the base
model. Resampling the same corpus to construct
\textit{Origin-Duplicated} provides further gains, increasing
Functional Pass@5 from 19.08\% to 23.44\% and Functional Pass@10 from
22.77\% to 25.93\%. Thus, additional training exposure accounts for
part of the improvement obtained by the larger corpora.

The prior augmentation strategies provide further gains, but their
effects vary with the data-construction method.
\textit{Origin-VerilogEval} reaches 30.03\% Functional Pass@10, while
the stronger \textit{Origin-CodeV} baseline reaches 35.50\%. This
indicates that code-to-description augmentation, particularly
multilevel summarization, improves the usefulness of the original RTL
corpus. Nevertheless, \textit{QADA-Unfiltered} outperforms all
non-QADA baselines on five of the six reported metrics and achieves
36.07\% Functional Pass@10. Relative to
\textit{Origin-Duplicated}, it improves Syntax Pass@1, Pass@5, and
Pass@10 by 8.50, 7.87, and 8.91 percentage points, respectively, and
Functional Pass@1, Pass@5, and Pass@10 by 8.30, 8.90, and 10.14
points. These results show that verified RTL rewriting provides
training variation beyond repeated exposure or alternative
description construction. Under these matched settings, synthesis-guided selection provides further gains. Compared with \textit{QADA-Unfiltered},
\textit{QADA-Augmented} improves Syntax Pass@1, Pass@5, and Pass@10 by
6.20, 12.71, and 3.25 percentage points, respectively, and Functional
Pass@1, Pass@5, and Pass@10 by 4.00, 5.19, and 6.19 points. It also
outperforms the strongest prior-work baseline,
\textit{Origin-CodeV}, by 7.30, 10.36, and 4.54 points on Syntax
Pass@1, Pass@5, and Pass@10, and by 8.90, 8.29, and 6.76 points on the
corresponding functional metrics. Because ADP is used only for sample
selection rather than as a training reward, these results suggest that
synthesis-guided corpus construction shifts the supervised training
distribution toward more useful RTL implementation patterns. Repeating all corpus comparisons with seeds 42, 123, and 2027, QADA-Augmented achieves the highest mean Syntax and Functional Pass@$k$ on both Meta-Llama-3-8B-Instruct and DeepSeek-Coder-6.7B-Instruct. Its mean Functional Pass@10 reaches 41.3\% and 70.5\%, respectively.

\subsection{Post-Synthesis Evaluation of Generated RTL}

Across all 50 RTLLM v2.0 tasks, QADA-Augmented yields valid candidates on 46 tasks, versus 38 for QADA-Unfiltered and at most 34 for the remaining baselines. Table~\ref{tab:generated_qor} compares ADP on the six common-support tasks. For each task, every model generates $n=20$ RTL candidates under the same decoding configuration. A candidate is included in the ADP statistics only if it passes functional validation, synthesizes successfully, and produces non-zero combinational area and critical-path delay. The valid-candidate count therefore measures functional and synthesis coverage, whereas average ADP measures implementation quality conditional on validity.

Panel (a) compares the original corpus with prior augmentation strategies. The results vary across tasks, indicating that additional training exposure, LLM rewriting, open-source RTL, and code-to-description augmentation do not consistently favor the same implementation structures. The VerilogEval- and CodeV-style baselines~\cite{liu2023verilogeval,zhao2025codev} occasionally reduce average ADP, but their valid-candidate counts remain lower than those of \textit{QADA-Augmented} on every task. For example, \textit{Origin-CodeV} obtains the lowest average ADP on \textit{multi\_16bit} (606.74 versus 609.96), but this average is based on only 3 valid candidates, compared with 13 for \textit{QADA-Augmented}. This distinction matters because average ADP is computed only over candidates satisfying both functional and synthesis requirements. Panel (b) presents the controlled comparisons central to QADA. Relative to the size-matched \textit{Origin-Duplicated} baseline, \textit{QADA-Augmented} reduces average ADP on all six tasks, from 15.80\% on \textit{multi\_16bit} to 62.20\% on \textit{radix2\_div}. It also produces more valid candidates on every task; for example, the valid count increases from 6 to 12 on \textit{alu}, from 9 to 18 on \textit{sub\_64bit}, and from 7 to 16 on \textit{RAM}. These results show that the gains cannot be explained solely by corpus size or additional optimizer updates.

Under the matched corpus settings described above, comparison with \textit{QADA-Unfiltered} assesses the effect of synthesis-guided selection. Relative to
\textit{QADA-Unfiltered}, this quality-aware selection reduces average
ADP on every task, from 2.54\% on \textit{multi\_16bit} to 46.11\% on
\textit{radix2\_div}, including 38.60\% on \textit{alu}, and increases
the valid-candidate count in all cases. Overall,
\textit{QADA-Augmented} achieves the lowest average ADP on five of the
six common-support tasks and the largest valid-candidate count on all
six. Together with the Pass@$k$ results in Table~\ref{tab:passk_comparison}, these findings show that verified rewriting provides structural variation, while synthesis-guided selection shifts supervised training toward RTL structures with better implementation outcomes, yielding more valid candidates and lower average ADP.

\section{Conclusion}

We presented QADA, a quality-aware data augmentation framework for Verilog code generation that combines rule-guided e-graph rewriting, independent equivalence checking, and synthesis-guided selection. QADA constructs a structurally diverse RTL corpus by favoring verified variants with improved post-synthesis quality. On RTLLM v2.0, it improves syntax and functional Pass@$k$ over the original corpus and size-matched augmentation baselines. The resulting model produces more functionally correct and synthesizable candidates with favorable ADP on jointly synthesis-evaluable tasks, supporting synthesis feedback as a useful data-selection signal beyond functional correctness and corpus scale.

\section*{Acknowledgments}
This work was supported by the Frontier Technology Research and Development Program of Jiangsu Province under Grant No. BF2025025 and in part by the Research Grants Council of the Hong Kong S.A.R., China, under Project Nos. C6003-24Y, T46-415/25-R, and 14202824.

\bibliography{aaai2027}

\clearpage
\appendix
\setcounter{secnumdepth}{2}
\setcounter{table}{0}
\setcounter{figure}{0}
\setcounter{algorithm}{0}
\renewcommand{\thetable}{A\arabic{table}}
\renewcommand{\thefigure}{A\arabic{figure}}
\renewcommand{\thealgorithm}{A\arabic{algorithm}}
\numberwithin{equation}{section}
\section*{Technical Appendices}
\section{Relationship to the Main Paper}

The main paper presents QADA as a data-construction framework rather than as a
standalone RTL optimizer. Given an original design $V_{\mathrm{org}}$, QADA
explores alternative implementations using rule-guided e-graph rewriting,
reconstructs complete Verilog candidates, verifies every candidate against the
original design, synthesizes verified candidates under paired settings, and
retains candidates with favorable post-synthesis area--delay product (ADP).
The selected variants augment the supervised fine-tuning corpus.

This document supplies details that do not fit in the main paper. In
particular, it clarifies that structural diversity means diversity of
implementations within a fixed functional equivalence class. QADA does not
invent new interfaces, pipeline stages, state machines, memories, or behavior.
It changes eligible combinational expression subtrees while preserving their
surrounding RTL context. The distinction is important: the purpose of the
rewriter is to expose different operator structures, factorizations, logic
depths, and synthesis mappings for the same task, not to increase functional
coverage by creating unrelated modules.

This supplementary material reports only the final QADA experiments used by
the submitted paper, including decontamination, TSMC 28-nm synthesis, a 20-ns
primary clock setting, size-matched baselines, and the final downstream
evaluation protocol. Preliminary results obtained with different corpora,
technology libraries, timing settings, or evaluation procedures are omitted,
because combining incompatible configurations would not constitute a
controlled comparison.

\section{End-to-End Data-Construction Pipeline}

For each retained source design, QADA performs the following stages:

\begin{enumerate}
    \item normalize the RTL and remove exact or near duplicates;
    \item parse the design and identify eligible combinational expression
          subtrees;
    \item translate each eligible subtree into a typed prefix expression;
    \item apply applicable rewrite rules in an e-graph;
    \item sample at most 20 candidate expressions and remove duplicates;
    \item substitute each expression into its original AST location and emit a
          complete Verilog design;
    \item reject candidates that fail parsing, elaboration, or Yosys-based
          equivalence checking;
    \item synthesize the remaining candidates and their parent design using
          identical settings; and
    \item retain lower-ADP variants for the quality-aware corpus.
\end{enumerate}

Let $\mathcal{C}(V)$ be the unique reconstructed candidates sampled for parent
$V$, and let $\mathcal{E}(V)\subseteq\mathcal{C}(V)$ contain candidates that
pass end-to-end equivalence checking. The quality-aware retained set is

\begin{equation}
\mathcal{Q}(V)=\left\{u\in\mathcal{E}(V):
\adp(u)<\adp(V)\right\}.
\end{equation}

The augmented dataset contains the original examples and sampled members of
$\mathcal{Q}(V)$. If fewer qualifying variants are available for a parent,
QADA does not relabel an inferior candidate as high quality. Corpus-level
sampling controls the total dataset size and original-to-augmented ratio.

\subsection{Why Verification and Synthesis Are Separate Filters}

Equivalence and implementation quality answer different questions. Formal
checking asks whether a reconstructed candidate implements the same bit-vector
function and sequential transition relation as its parent. Synthesis asks how
that verified expression is mapped under a particular library, constraint set,
and optimization flow. A candidate may be equivalent but synthesize poorly;
conversely, a low static expression cost does not guarantee favorable mapped
area or delay. QADA therefore does not substitute synthesis success for
correctness, and it does not substitute formal equivalence for quality
measurement.

This separation also explains the comparison with LLM-based rewriting. An LLM
can generate broad textual changes and a verifier can reject incorrect outputs,
but verification does not improve the yield of the generator itself. QADA
instead explores a constrained rule-defined equivalence space and uses formal
checking as an independent end-to-end safeguard for reconstruction and
Verilog-specific semantic corner cases.

\section{RTL Representation and Rewrite Scope}

\subsection{Bidirectional AST--S-Expression Conversion}

QADA parses Verilog into an abstract syntax tree (AST). An eligible expression
is recursively encoded in prefix form, so operator precedence and operand
nesting are explicit. For example,

\begin{equation}
(a\ll b)\ll c
\quad\longleftrightarrow\quad
(\textsc{ShiftLeft}\ (\textsc{ShiftLeft}\ a\ b)\ c).
\end{equation}

The e-graph operates on this symbolic form. During materialization, the sampled
S-expression is converted back into an expression AST and substituted only at
the original source location. Declarations, module ports, event controls, and
the rest of the AST are preserved. Parentheses and explicit intermediate casts
or extensions are emitted where required to retain the intended bit-vector
interpretation.

The round trip is treated as an implementation that must be checked, not as an
assumed proof of correctness. This design choice is motivated by Verilog's
context-dependent sizing rules: two mathematically equal integer expressions
can differ after finite-width truncation, sign extension, unsized-constant
interpretation, or logical-versus-arithmetic shifting. Every reconstructed
candidate therefore proceeds through full-design elaboration and equivalence
checking.

\subsection{Supported and Preserved Constructs}

The parser accepts a conservative synthesizable IEEE 1364-2005 Verilog subset.
Within accepted modules, rewrite targets can include fixed-width arithmetic,
logical and bitwise operators, comparisons, conditional expressions,
concatenations, bit selections, and shifts whose semantics can be resolved
conservatively. Targets may occur in continuous assignments and in
combinational expressions used by procedural assignments, conditions,
next-state logic, and output logic.

The following structures are preserved rather than rewritten:

\begin{itemize}
    \item module names, ports, parameter interfaces, and hierarchy;
    \item clock and reset event controls;
    \item registers, state variables, nonblocking-assignment boundaries, and
          pipeline stages;
    \item memory declarations, memory organization, and memory-port structure;
    \item the ordering and priority semantics of procedural control flow; and
    \item generate-time structure outside an eligible materialized expression.
\end{itemize}

Accordingly, QADA does not perform retiming, register insertion or removal,
FSM re-encoding, memory restructuring, pipeline modification, or interface
changes. In a sequential design, it rewrites only combinational functions
between existing state elements. This preservation creates a direct
correspondence between the original and candidate state boundaries, which
supports equivalence checking of next-state and output functions under shared
inputs and state variables.

\subsection{Semantic Applicability Conditions}

Rules are interpreted over finite-width synthesis-oriented bit vectors, not
unbounded mathematical integers. Before enabling a width- or sign-sensitive
rule, QADA checks the available type and context information. The relevant
conditions include:

\begin{itemize}
    \item operand and result widths, including the width of intermediate
          expressions;
    \item signedness of operands and the effective signedness of the result;
    \item truncation or extension introduced by the destination context;
    \item whether a constant is explicitly sized and whether it is signed;
    \item whether a right shift is logical or arithmetic;
    \item whether a shift amount is statically resolvable where required; and
    \item whether a transformation changes behavior in the presence of
          synthesis-irrelevant four-state distinctions.
\end{itemize}

Ambiguous cases are skipped. QADA uses two-valued, synthesis-oriented semantics
consistent with downstream logic synthesis and Yosys equivalence checking; it
does not claim to preserve every possible X/Z-sensitive simulation effect.

\section{Rewrite Rules and Structural Diversity}

QADA uses 76 rules collected from algebraic identities, compiler
transformations, Boolean simplification, and hardware-oriented datapath
patterns. The rules are organized by semantic family, and applicability checks
specialize a symbolic identity to the concrete widths and signedness of the
matched RTL expression. Table~\ref{app:tab:rules} gives representative rules and
the conditions most important for interpreting them safely. Here, $?$ denotes
an arbitrary matched subexpression.

\begin{table*}[t]
\centering
\setlength{\tabcolsep}{4pt}
\begin{tabular}{p{0.13\textwidth}p{0.31\textwidth}p{0.46\textwidth}}
\toprule
Family & Representative transformation & Required interpretation or condition \\
\midrule
Boolean absorption
& $A\land(A\lor B)\rightarrow A$
& Operands are interpreted as Boolean conditions. \\
Bitwise absorption
& $A\mathbin{|}(A\mathbin{\&}B)\rightarrow A$
& Operands have compatible vector widths; the operation is bitwise. \\
Idempotence
& $A\lor A\rightarrow A$; $A\mathbin{\&}A\rightarrow A$
& Result width and Boolean/bitwise operator class are preserved. \\
Double negation
& $\neg(\neg A)\rightarrow A$
& Logical and bitwise negation are kept distinct. \\
Reassociation
& $A+(B+C)\leftrightarrow(A+B)+C$
& Intermediate-width and overflow behavior must match in the concrete context. \\
Factorization
& $A B+A C\rightarrow A(B+C)$
& Signedness, multiplication width, addition width, and final truncation agree. \\
Identity/\allowbreak annihilator
& $A+0\rightarrow A$;\allowbreak{} $A\times1\rightarrow A$;\allowbreak{} $A\times0\rightarrow0$
& Constants are emitted with compatible size and signedness. \\
Strength reduction
& $A\times2\leftrightarrow A\ll1$
& The shift and multiplication use an equivalent result width and signedness. \\
Shift merging
& $(A\ll B)\ll C\leftrightarrow A\ll(B+C)$
& Intermediate truncation cannot discard information needed by the merged form. \\
Power-of-two mapping
& $A\times2^B\leftrightarrow A\ll B$
& Power and shift amount are valid, and extension/truncation behavior matches. \\
Bit extraction
& $(A\gg B)\mathbin{\&}1\rightarrow A[B]$
& The shift is logical, the selected index is valid, and the result is one bit. \\
XOR expansion
& $A\oplus B\rightarrow(A\mathbin{\&}\neg B)\mathbin{|}(\neg A\mathbin{\&}B)$
& All operators are bitwise and widths are compatible. \\
Modular simplification
& $A\bmod1\rightarrow0$
& The concrete language semantics of the operands and result are respected. \\
\bottomrule
\end{tabular}
\caption{Representative QADA rewrite families. Symbolic identities are enabled
only when their finite-width Verilog interpretations agree. Independent
full-design equivalence checking remains mandatory after materialization.}
\label{app:tab:rules}
\end{table*}

The 76-rule count alone does not determine the size of the explored space.
Equality saturation repeatedly applies rules at all matching e-classes, so
local transformations compose. Reassociation can expose a factorization;
factorization can expose a constant; strength reduction can expose a shift
merge. Because an e-graph adds alternatives without deleting the original
representation, different rule orders coexist and the conventional
phase-ordering problem is reduced.

Structural richness is therefore measured in the AST/S-expression space under
functional equivalence. Variants may differ in operator count, tree depth,
sharing opportunities, mux structure, Boolean form, or arithmetic
factorization. They may consequently induce different mapped netlists even
when their behavioral relation is identical.

\section{Bounded Randomized Candidate Extraction}

Exhaustively enumerating every expression represented by a saturated e-graph
is generally impractical because the represented equivalence space can grow
combinatorially. QADA instead uses bounded randomized extraction. For each
parent design, it attempts at most 20 complete candidate extractions. At an
e-class, the extractor selects an e-node and recursively selects compatible
children until a complete expression is constructed. Canonical serialized
S-expressions are used as keys, so repeated samples and formatting-only changes
do not create additional variants.

\begin{algorithm}[t]
\caption{Bounded extraction and quality-aware filtering}
\label{app:alg:extract}
\begin{algorithmic}[1]
\REQUIRE Parent RTL $V$, extraction budget $B=20$
\ENSURE Verified lower-ADP variants $\mathcal{Q}(V)$
\STATE Parse $V$ and construct an e-graph for each eligible expression
\STATE Apply applicable rewrite rules subject to resource limits
\STATE $S\leftarrow\emptyset$
\FOR{$i=1$ to $B$}
    \STATE $e\leftarrow$ recursively sample a complete expression from the root e-class
    \STATE Insert canonical expression $e$ into $S$
\ENDFOR
\STATE $Q\leftarrow\emptyset$
\FOR{each unique $e\in S$}
    \STATE Reconstruct complete candidate RTL $u$ by substituting $e$ into $V$
    \IF{$u$ parses and elaborates and $u\equiv V$ under end-to-end checking}
        \STATE Synthesize $u$ with the same setup used for $V$
        \IF{$\adp(u)<\adp(V)$}
            \STATE $Q\leftarrow Q\cup\{u\}$
        \ENDIF
    \ENDIF
\ENDFOR
\RETURN $Q$
\end{algorithmic}
\end{algorithm}

The sampling seed affects which valid expressions are visited, but it cannot
turn an invalid expression into an accepted sample: every materialized output
must pass the same verification and synthesis filters. The fixed budget is a
practical tradeoff because every additional candidate incurs reconstruction,
formal checking, and commercial synthesis cost. Under the reported setting,
the extraction stage produces an average of 6.29 unique structural variants
per parent before synthesis-guided filtering.

\section{Equivalence Validation}

\subsection{Validation Procedure}

Each candidate is compared with its parent rather than with another rewritten
candidate. The flow first checks parsing and elaboration. It then constructs a
miter that places the two implementations under common inputs. For
combinational logic, an output inequality creates the proof obligation. For
sequential designs, preserved state boundaries allow corresponding next-state
and output functions to be compared under common input and state variables.
Yosys~\cite{wolf2013yosys} lowers and simplifies the designs and applies
SAT-based proof procedures to the resulting miter~\cite{brand1993verification,gupta2006sat}.

Acceptance requires the configured proof to establish equivalence. A timeout,
unsupported construct, elaboration disagreement, proof failure, or discovered
counterexample causes rejection. Rejected candidates do not reach the quality
selection stage and are excluded from reported synthesis results.

\subsection{Why Locally Valid Rules Can Still Produce a Rejected Candidate}

During development, end-to-end checking identified reconstruction-level corner
cases involving truncation and extension, overflow boundaries, signed/unsigned
mixing, and constant sizing. Such a rejection does not imply that an abstract
algebraic identity is false. It indicates that either its applicability
condition was insufficient for the concrete Verilog context or that the
AST--S-expression--AST round trip did not preserve that context. This is why
QADA retains both safeguards: rule conditions reduce the creation of unsafe
candidates, while whole-design checking prevents an unsafe materialization from
entering the corpus.

\section{Synthesis-Guided Quality Selection}

For every verified candidate $u$ and its parent $V$, QADA invokes Synopsys
Design Compiler with the same technology library, operating conditions,
constraints, scripts, and optimization settings. It computes

\begin{equation}
\adp(V)=A_{\mathrm{comb}}(V)D_{\mathrm{crit}}(V),
\end{equation}

where $A_{\mathrm{comb}}$ is combinational cell area and
$D_{\mathrm{crit}}$ is critical-path delay. Combinational area is used because
the rewrite stage preserves registers, memories, and pipeline boundaries.
Candidates with missing, zero, or invalid reports are excluded. The selection
criterion is strict: a candidate is retained only if its measured ADP is lower
than that of its own parent under the paired run.

Equivalent expressions can have different ADP because elaboration and
technology mapping expose different sharing, factoring, mux, buffering, and
cell-selection opportunities. For example, provided the intermediate width
prevents information loss, replacing two cascaded variable shifts
$(A\ll B)\ll C$ with $A\ll(B+C)$ can consolidate shift structure. The benefit
is empirical rather than assumed: QADA measures the mapped results and retains
the variant only when the actual paired synthesis result improves.

The reported augmentation table in the main paper therefore characterizes the
coverage and magnitude of improvements found by the selection pipeline; it is
not an unbiased estimate that a random rewrite will always improve ADP. The
downstream
\qadau{} versus \qadaa{} comparison is the controlled experiment that tests
whether quality-aware selection produces a more useful training distribution.

\section{Additional Timing-Constraint Sensitivity Study}

The main experiments use a 20-ns primary clock period and report paired 28-nm
results. To examine whether the rewritten designs depend on a single relaxed
constraint, we additionally synthesized representative retained designs at
100, 80, 50, 30, 20, and 10 ns while holding the other synthesis settings
fixed. Table~\ref{app:tab:clock_sweep} reports the resulting worst negative slack
(WNS), area, delay, and ADP. These are sensitivity runs for fixed retained
designs, not a replacement for the paired main-paper table; small differences
from the main table can arise because this sweep is a separate synthesis batch.

\begin{table*}[t]
\centering
\setlength{\tabcolsep}{3.5pt}
\begin{tabular}{llrrrrrr}
\toprule
Design & Metric & 100 ns & 80 ns & 50 ns & 30 ns & 20 ns & 10 ns \\
\midrule
\multirow{4}{*}{ALU}
& WNS (ns) & 97.92 & 77.92 & 47.92 & 27.92 & 17.92 & 7.92 \\
& Area ($\mu$m$^2$) & 1184.78 & 1184.78 & 1184.78 & 1184.78 & 1184.78 & 1187.68 \\
& Delay (ns) & 2.08 & 2.08 & 2.08 & 2.08 & 2.08 & 2.08 \\
& ADP & 2464.34 & 2464.34 & 2464.34 & 2464.34 & 2464.34 & 2470.37 \\
\midrule
\multirow{4}{*}{FMA}
& WNS (ns) & 95.90 & 75.90 & 45.90 & 25.90 & 15.90 & 5.91 \\
& Area ($\mu$m$^2$) & 4324.57 & 4324.57 & 4324.57 & 4324.57 & 4324.57 & 4328.86 \\
& Delay (ns) & 4.10 & 4.10 & 4.10 & 4.10 & 4.10 & 4.09 \\
& ADP & 17730.75 & 17730.75 & 17730.75 & 17730.75 & 17730.75 & 17705.02 \\
\midrule
\multirow{4}{*}{MUX}
& WNS (ns) & 98.44 & 78.44 & 48.44 & 28.44 & 18.44 & 8.44 \\
& Area ($\mu$m$^2$) & 3128.58 & 3129.21 & 3129.21 & 3129.21 & 3129.21 & 3129.21 \\
& Delay (ns) & 1.54 & 1.54 & 1.54 & 1.54 & 1.54 & 1.54 \\
& ADP & 4818.01 & 4818.98 & 4818.98 & 4818.98 & 4818.98 & 4818.98 \\
\midrule
\multirow{4}{*}{MCM}
& WNS (ns) & 97.31 & 77.31 & 47.31 & 27.31 & 17.31 & 7.31 \\
& Area ($\mu$m$^2$) & 4025.07 & 4159.51 & 4159.39 & 4159.51 & 4159.51 & 4159.64 \\
& Delay (ns) & 2.68 & 2.68 & 2.68 & 2.68 & 2.68 & 2.68 \\
& ADP & 10787.19 & 11147.49 & 11147.15 & 11147.49 & 11147.49 & 11147.83 \\
\midrule
\multirow{4}{*}{MIPS CPU}
& WNS (ns) & 93.47 & 73.48 & 43.47 & 23.48 & 13.47 & 3.47 \\
& Area ($\mu$m$^2$) & 28791.50 & 28803.73 & 28807.13 & 28836.36 & 28811.66 & 28806.50 \\
& Delay (ns) & 6.51 & 6.51 & 6.51 & 6.51 & 6.51 & 6.51 \\
& ADP & 187432.69 & 187512.25 & 187534.40 & 187724.70 & 187563.93 & 187530.30 \\
\bottomrule
\end{tabular}
\caption{Timing-constraint sensitivity of representative retained QADA
designs under the TSMC 28-nm flow. ADP is in $\mu\mathrm{m}^{2}\!\cdot\!\mathrm{ns}$.
Positive WNS indicates that the design meets the applied constraint.}
\label{app:tab:clock_sweep}
\end{table*}

All listed designs remain timing-clean at 10 ns. In several cases the mapped
area and delay are unchanged across much of the sweep, indicating that the
constraint remains looser than the intrinsic critical path. At tighter
constraints, the synthesis tool may resize cells or alter buffering, causing
small ADP fluctuations. MCM exhibits a larger step between 100 and 80 ns,
which is consistent with a discrete mapping change rather than a monotonic
property of the RTL expression. These results should not be interpreted as
showing that tighter constraints always improve or preserve ADP; they show that
the examined retained designs remain synthesizable and timing-clean throughout
the tested range.

\section{Dataset Construction and Controls}

\subsection{Decontamination}

All training corpora are decontaminated against RTLLM v2.0 before fine-tuning.
Exact duplicates are detected after normalizing Verilog tokens. Near-duplicate
candidates are retrieved with MinHash over token 5-grams and then evaluated
using exact Jaccard similarity~\cite{broder1997resemblance}. Samples with
similarity at least 0.8 are removed. Samples above 0.6 are manually inspected
for common functionality, structure, interfaces, and provenance. When a parent
is removed, every variant derived from it is also removed, preventing
augmentation from reintroducing a contaminated design.

This procedure removes more than 3,000 original designs and nearly 10,000
variants. No exact benchmark match remains, and the maximum retained Jaccard
similarity is 0.093. Decontamination is applied consistently across comparison
corpora so that QADA does not receive a looser overlap criterion than the
baselines.

\subsection{Size-Matched Corpora}

The submitted experiments use an \origin{} corpus of 20,428 designs and seven
comparison corpora of 78,530 examples. The larger corpora are matched in number
of training examples. \textsc{Origin-Duplicated} resamples the original corpus
and therefore controls for additional optimizer updates and repeated exposure
without adding semantic content. \textsc{Origin-LLMRewrite},
\textsc{Origin-OpenRTLSet}, \textsc{Origin-VerilogEval}, and
\textsc{Origin-CodeV} represent alternative augmentation strategies.

The most direct quality-awareness control compares \qadau{} and \qadaa{}.
They use the same source parents, per-parent augmentation budget,
original-to-augmented ratio, total corpus size, and sampling seed. Both draw
from formally verified e-graph variants. \qadau{} samples verified variants
without using post-synthesis quality, whereas \qadaa{} admits only variants
with lower ADP than their parent. Thus, the difference between these two
corpora isolates the synthesis-guided selection criterion more directly than a
comparison with an unrelated augmentation method.

Table~\ref{app:tab:corpora} summarizes the role of every training condition. It is
important that ``size matched'' refers to the number of training examples and
optimizer updates, not to token-for-token identity: the augmentation methods
naturally produce responses and instructions of different lengths.

\begin{table*}[t]
\centering
\setlength{\tabcolsep}{4pt}
\begin{tabular}{p{0.20\textwidth}rp{0.28\textwidth}p{0.32\textwidth}}
\toprule
Training corpus & Examples & Added information & Primary controlled question \\
\midrule
Base Model & -- & No supervised RTL fine-tuning & Zero-shot reference \\
\origin & 20,428 & Original decontaminated RTL & Effect of ordinary domain fine-tuning \\
\textsc{Origin-Duplicated} & 78,530 & Repeated original examples & Effect of scale and additional updates alone \\
\textsc{Origin-LLMRewrite} & 78,530 & LLM-generated RTL rewrites & Open-ended generate-and-verify augmentation \\
\textsc{Origin-OpenRTLSet} & 78,530 & Additional open-source RTL & More unrelated real RTL at matched size \\
\textsc{Origin-VerilogEval} & 78,530 & Concise generated descriptions & Code-to-description instruction augmentation \\
\textsc{Origin-CodeV} & 78,530 & Multilevel generated summaries & Stronger structured description augmentation \\
\qadau & 78,530 & Verified e-graph variants sampled without ADP selection & Benefit of constrained verified structural variation \\
\qadaa & 78,530 & Verified variants with lower parent-relative ADP & Incremental benefit of synthesis-guided quality selection \\
\bottomrule
\end{tabular}
\caption{Training-corpus controls used in the submitted QADA evaluation.}
\label{app:tab:corpora}
\end{table*}

\subsection{Why Corpus Size Alone Does Not Explain the Result}

Resampling \origin{} does improve some Pass@$k$ metrics, confirming that
additional training exposure is a real contributor. However,
\textsc{Origin-Duplicated} remains below \qadaa{} on all reported syntax and
functional metrics. The comparison does not support the claim that every gain
comes only from increasing the number of rows. It indicates that the content
of the added examples---verified implementation diversity and, additionally,
quality-aware selection---changes the learned candidate distribution.

The strongest evidence for the quality signal is the controlled
\qadau{}--\qadaa{} comparison. Since the two corpora are matched beyond total
size, the observed improvements in Pass@$k$, valid-candidate coverage, and
conditional ADP are associated with which verified variants are selected, not
merely with how many examples are presented.

\section{Fine-Tuning and Evaluation Details}

The primary experiments use Meta-Llama-3-8B-Instruct~\cite{grattafiori2024llama} with
LoRA~\cite{hu2022lora} implemented in LLaMA-Factory~\cite{zheng2024llamafactory}.
LoRA rank is 8 and is applied to all configured target modules. Training uses a
per-device batch size of 4 and eight gradient-accumulation steps, giving an
effective batch size of 32. The learning rate is $10^{-4}$ with cosine decay
and a 10\% warmup ratio. Maximum sequence length is 2048 tokens, bf16 mixed
precision is enabled, and every corpus is trained for one epoch on an NVIDIA
L40 GPU with seed 42.

RTL-target corpora use the module declaration as the instruction and the
complete Verilog module as the response. For the code-to-description controls,
Meta-Llama-3-8B-Instruct produces one annotation for each original design at
temperature 0.4. The VerilogEval-style condition uses a concise functional
specification, while the CodeV-style condition combines module-, block-, and
implementation-level summaries. Both keep the original RTL as the target and
are resampled to the common 78,530-example size with seed 42.

For each of the 50 RTLLM v2.0 tasks, a model generates 20 candidates at
temperature 0.5 and top-$p$ 1.0 with seed 42. No iterative repair is applied.
Syntax Pass@$k$ requires successful compilation; Functional Pass@$k$ also
requires passing the supplied simulation testbench. With $n=20$ samples and
$c$ successful samples, the unbiased estimator is

\begin{equation}
\operatorname{Pass@}k=\mathbb{E}_{\mathrm{tasks}}
\left[1-\frac{\binom{n-c}{k}}{\binom{n}{k}}\right].
\end{equation}

Across the size-matched conditions, only the training corpus changes. Model,
training schedule, number of optimizer updates, decoding, prompts, processing,
and evaluation remain fixed.

\subsection{Prompts and Sample Formatting}

For RTL-target corpora, the instruction is the module declaration, including
the module name, parameter list when present, port names, directions, and
declared widths. The response is the complete module implementation. A
schematic example is:

\begin{quote}
\textbf{Instruction:} Complete a synthesizable Verilog implementation for the
following interface: \texttt{module m(input [7:0] a, b, output [8:0] y);}

\textbf{Response:} The complete Verilog module, including declarations,
behavior, and \texttt{endmodule}.
\end{quote}

The augmentation changes only the response RTL associated with a parent
interface; it does not fabricate a different specification for an equivalent
variant. Consequently, several training examples may share an instruction but
provide different verified implementations. This aligned one-to-many
supervision is the intended data augmentation signal.

The VerilogEval-style annotation prompt asks for a concise functional
description grounded only in the provided module. The CodeV-style prompt asks
for complementary module-level purpose, block-level behavior, and
implementation-level details. Generated annotations are treated as inputs;
the original RTL remains the response. Annotations that expose source-collection
identity or benchmark provenance are not retained, and the same
decontamination parent policy applies.

At inference time, each RTLLM v2.0 natural-language problem is formatted using
the same evaluation wrapper for every trained model. The model is asked to
return a complete synthesizable module matching the specified interface. No
compiler message, simulation counterexample, synthesis report, or iterative
repair feedback is supplied after generation.

\section{Post-Synthesis Evaluation of Generated RTL}

A generated candidate enters the QoR statistics only if it passes the
functional testbench, synthesizes successfully, and produces non-zero area and
delay. The number of valid candidates therefore measures joint functional and
synthesis coverage. Average ADP is conditional on this validity filter and
should be interpreted together with the count.

The main paper uses a common-support subset of six RTLLM v2.0 tasks. A task is
included only if every compared training corpus produces at least one valid
candidate. This criterion is evaluated before comparing ADP values and does not
select tasks because QADA happens to have low ADP. Common support avoids an
undefined average for methods with no valid outputs, but it also means that the
QoR table is not a claim about all 50 benchmark tasks.

Conditional averages can be misleading when counts differ substantially. For
example, a method may obtain a low mean from only a few valid candidates while
another produces many more valid candidates with a similar mean. The submitted
table reports both quantities. QADA-Augmented has the highest valid-candidate
count on all six common-support tasks and the lowest mean ADP on five, while
being narrowly second on \texttt{multi\_16bit}. This supports a joint
interpretation: quality-aware training improves the probability of producing a
usable candidate and generally shifts valid outputs toward favorable mapped
implementations.

\section{Processor-Scale Behavior}

The MIPS CPU and VexRiscv experiments test whether useful rewrite opportunities
remain in larger designs. The VexRiscv mapped design contains approximately
140K cells, and QADA obtains a 3.54\% ADP reduction; the MIPS CPU result is
12.59\% under the submitted paired setup. These gains are not attributed to a
single universally dominant rewrite.

In processor RTL, eligible expressions are spread across decode conditions,
control predicates, datapath selection, write-back logic, arithmetic units,
and interfaces. Boolean normalization can simplify repeated control terms;
factorization can expose shared decode or enable conditions; shift and
arithmetic rules can change datapath depth; and mux-style restructuring can
change how synthesis recognizes selection logic. The final mapped effect is the
accumulation of many local changes under global synthesis optimization.

These results establish feasibility beyond small kernels, but they do not imply
that QADA rewrites every part of a processor. Memories, pipeline stages,
sequential boundaries, and unsupported constructs remain unchanged. The
percentage of eligible logic and the availability of profitable equivalent
forms depend on the source coding style and design structure.

\section{Power and Metric Scope}

ADP is the selection objective in the submitted QADA study. Earlier diagnostic
experiments also inspected Design Compiler power estimates and found that the
observed average trend was not obtained by uniformly increasing power, although
some individual designs showed small increases. Those preliminary power values
are not mixed into the submitted table because power estimation depends on
activity assumptions and because the final AAAI selection protocol is defined
by ADP.

Accordingly, the paper should be read as demonstrating quality-aware selection
for area and delay, not as claiming universal improvement in every PPA metric.
A power-aware extension could use measured power or a multi-objective Pareto
criterion, provided switching activity, clocks, operating conditions, and
reporting methodology are controlled consistently for every parent--candidate
pair.

\section{Reproducibility Checklist}

To reproduce a QADA comparison, the following information should be fixed and
recorded:

\begin{itemize}
    \item exact source-design list and licenses;
    \item parser version, accepted-language policy, and rejected files;
    \item normalization, MinHash, Jaccard, and manual-review settings;
    \item rewrite-rule version and finite-width applicability checks;
    \item e-graph resource limits, extraction budget, and random seed;
    \item canonicalization and duplicate-removal procedure;
    \item Yosys version, miter construction, proof commands, and time limits;
    \item synthesis-tool and library versions, operating corner, clocks,
          constraints, scripts, and optimization options;
    \item exact definitions of combinational area, critical-path delay, and
          invalid reports;
    \item parent-to-variant mapping and quality-selection decision;
    \item corpus sampling policy and original-to-augmented ratio;
    \item model checkpoint, LoRA target modules, optimizer configuration,
          sequence length, seeds, and number of updates;
    \item decoding prompts, temperature, top-$p$, sample count, and repair
          policy; and
    \item benchmark versions, testbenches, synthesis-validity criteria, and
          common-support task list.
\end{itemize}

Reporting the parent-to-variant relation is especially important. It permits
auditing that a selected candidate was compared against its own original under
identical synthesis settings and that removing a contaminated parent also
removed all of its descendants.

\section{Limitations and Validity Considerations}

\paragraph{Language coverage.}
QADA intentionally supports a conservative Verilog subset. Unsupported
SystemVerilog constructs, unusual elaboration behavior, and X/Z-sensitive
semantics restrict coverage. Extending the parser is not sufficient by itself;
the type analysis, rewrite conditions, reconstruction, and equivalence flow
must be extended consistently.

\paragraph{Finite extraction budget.}
Twenty attempts do not enumerate the full e-graph. A profitable expression may
remain unsampled, and different seeds can visit different valid candidates.
The reported method is bounded randomized exploration, not exhaustive search.

\paragraph{Tool and technology dependence.}
ADP is measured with a particular synthesis tool, library, corner, and
constraint set. Relative trends on the tested 28-nm flow are encouraging, and
the timing sweep shows robustness of representative designs, but an expression
selected for one flow is not guaranteed to dominate under every technology or
objective.

\paragraph{Selection bias in the augmentation table.}
Because QADA explicitly retains lower-ADP candidates, the selected-variant
table demonstrates that the search finds improvements; it does not estimate the
average effect of an arbitrary rewrite. The unfiltered-versus-quality-aware
downstream comparison is necessary to evaluate the training value of the
selection signal.

\paragraph{Conditional QoR averages.}
Generated-RTL ADP is computed only for functionally correct and synthesizable
candidates. Counts and averages must be read jointly. Common support improves
comparability but reduces the evaluated task set.

\paragraph{Causal interpretation.}
The size-matched controls isolate several major factors, but supervised
fine-tuning remains a stochastic optimization process. Results establish a
consistent association under the evaluated settings. The main paper additionally
reports three-seed comparisons on two backbones; broader repetitions would
provide a fuller estimate of variance.

\section{Concluding Remarks}

The supplementary evidence reinforces the central claim of the submitted
paper: functionally equivalent RTL implementations are not interchangeable as
training examples. QADA uses constrained structural exploration to generate
alternatives, end-to-end checking to protect correctness, and paired synthesis
to distinguish candidates by measured implementation quality. The
size-matched controls show that repeated exposure alone does not account for
the downstream gains, while the controlled unfiltered comparison indicates
that synthesis-guided selection contributes beyond verified rewriting itself.
At the same time, the scope of the conclusions is deliberately bounded by the
supported language subset, extraction budget, synthesis flow, and validity
filters described in this document.

\end{document}